%% file: main.tex
\documentclass[a4paper,twoside]{article}

\usepackage{epsfig}
\usepackage{subcaption}
\usepackage{calc}
\usepackage{amssymb}
\usepackage{amstext}
\usepackage{amsmath}
\usepackage{amsthm}
\usepackage{multicol}
\usepackage{pslatex}
\usepackage{apalike}
\usepackage{glossaries}
\usepackage{algorithm2e}
\usepackage[bottom]{footmisc}
\usepackage{xcolor}
\usepackage{graphicx}
\usepackage{booktabs}
\usepackage{multirow}
\usepackage{float}
\usepackage{ulem}

\usepackage{SCITEPRESS}     

\begin{document}

\title{BevGAN: Generative Fisheye Cross-View Transformers}

\author{\authorname{Rania Benaissa\sup{1}, Antonyo Musabini \sup{1}, Rachid Benmokhtar \sup{1}, \\ Manikandan Bakthavatchalam \sup{1}
and Xavier Perrotton \sup{1}
}
\affiliation{\sup{1}Valeo, Brain Division $\lvert$ anSWer AI R\&D center, Créteil 94000, France}
 }



\input{paper_sections/glossary}
\input{paper_sections/abstract}

\onecolumn \maketitle \normalsize \setcounter{footnote}{0} \vfill

\input{paper_sections/introduction}
\input{paper_sections/related_work}

\input{paper_sections/methodology}

\input{paper_sections/experiments}

\input{paper_sections/conclusion}

\bibliographystyle{apalike}
{\small
\bibliography{main}}
\end{document}

%% file: paper_sections/glossary.tex
\newacronym{bev}{BEV}{Bird Eye View}
\newacronym{ipm}{IPM}{Inverse Perspective Mapping}
\newacronym{gan}{GAN}{Generative Adversarial Networks}
\newacronym{cgan}{cGANs}{Conditional Generative Adversarial Networks}
\newacronym{pd}{PD}{Parallel Domain}
\newacronym{psnr}{PSNR}{Peak Signal-to-Noise Ratio}
\newacronym{msssim}{MS-SSIM}{Multi-Scale Structural SIMilarity}
\newacronym{sd}{SD}{Sharpness Difference}
\newacronym{lpips}{LPIPS}{Learned Perceptual Image Patch Similarity}
\newacronym{fid}{FID}{Frechet Inception Distance}
\newacronym{lsgan}{LSGAN}{Least Squares GAN}
\newacronym{mlp}{MLP}{Multi-Layer Perceptron}
\newacronym{adas}{ADAS}{Advanced Driver Assistance Systems}
\newacronym{slam}{SLAM}{Simultaneous Localization and Mapping}

%% file: paper_sections/abstract.tex

\abstract{
Current parking assistance and monitoring systems synthesize \acrfull{bev} images to improve drivers visibility. These \acrshort{bev} images are created using a popular perspective transform called \acrfull{ipm}, which projects pixels of surround-view images captured by onboard fisheye cameras onto a flat plane. However, \acrshort{ipm} faces challenges in accurately representing objects with varying heights and seamlessly stitching together the projected surround-views due to its reliance on rigid geometric transformations. To address these limitations, we present BevGAN, a novel geometry-guided \acrfull{cgan} model that combines multi-scale discriminators along with a transformers-based generator that leverages fisheye cameras calibration and attention-mechanisms to implicitly model geometrical transformations between the views. Experimental results demonstrate that BevGAN outperforms IPM and state-of-the-art cross-view image generation methods in terms of image fidelity and quality. Compared to IPM, we report an improvement of $+6.2 db$ on \acrshort{psnr} and $+170\%$ on \acrshort{msssim} when evaluated on a synthetic dataset depicting both parking and driving scenarios. Furthermore, the generalization ability of BevGAN on real-world fisheye images is also demonstrated through zero-shot inference.}

%% file: paper_sections/introduction.tex
\section{\uppercase{Introduction}}
\label{sec:intro}

Automotive Surround-view Systems (SVS) assist vehicles in navigating through unpredictable real-world scenarios, reducing risks of accidents by making real-time, high-confidence decisions. 

SVS involves four wide-angle fisheye lens cameras known as the surround-view cameras (SVCs), which are already mounted in vehicles and offer a large field of view (up to 195°). Numerous manufacturers like BMW, Mercedes, Toyota and Hyundai, integrate such systems into their around-view monitors \cite{truecar}. The market size of these systems was estimated around USD 2734.6 million in 2022 with an expected increase to USD 43815.1 million by 2031 \cite{businessresearchinsights}.

\begin{figure}[tb]
\belowcaptionskip1ex
  \centering
  \begin{subfigure}{0.24\columnwidth}
    \includegraphics[width=\textwidth]{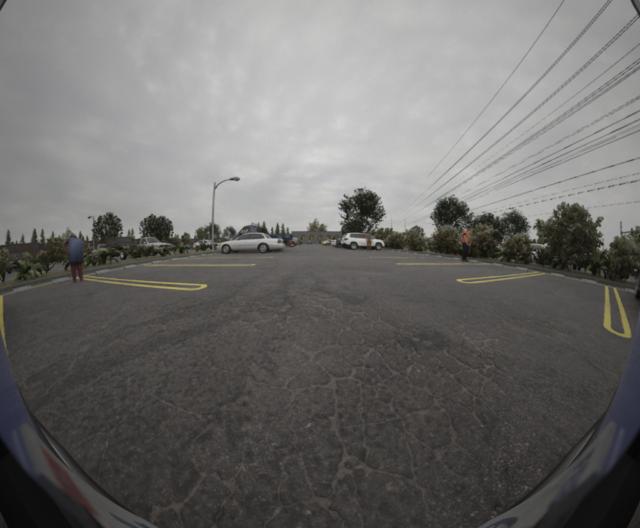}
    \caption{Front.}
    \label{fig:intro_front_fisheye}
  \end{subfigure}
  \begin{subfigure}{0.24\columnwidth}
    \includegraphics[width=\textwidth]{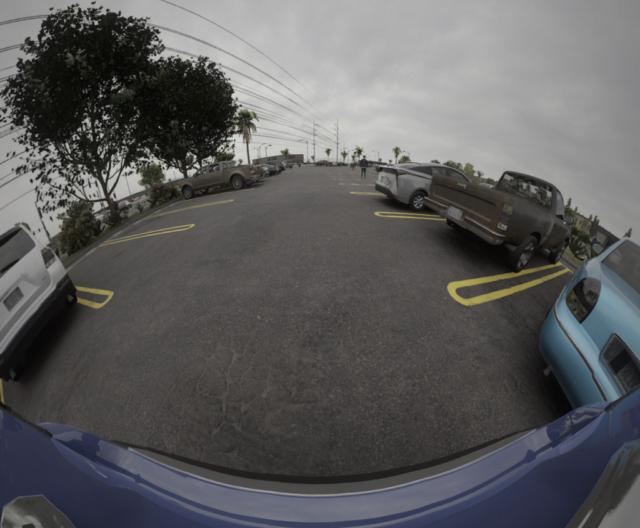}
    \caption{Rear.}
    \label{fig:intro_rear_fisheye}
  \end{subfigure}
  \begin{subfigure}{0.24\columnwidth}
    \includegraphics[width=\textwidth]{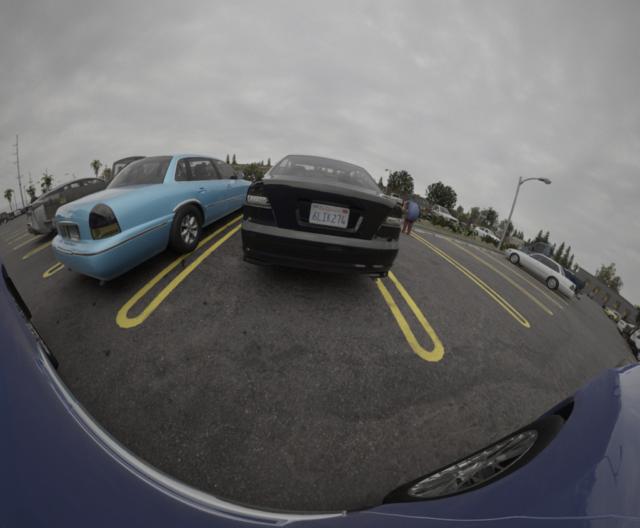}
    \caption{Left.}
    \label{fig:intro_left_fisheye}
  \end{subfigure}
  \begin{subfigure}{0.24\columnwidth}
    \includegraphics[width=\textwidth]{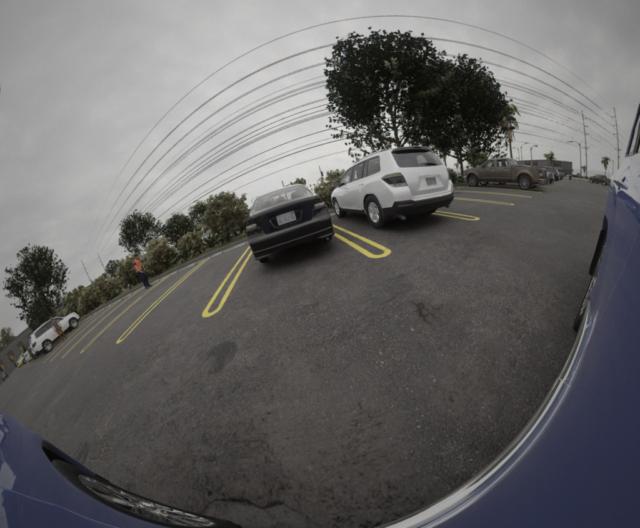}
    \caption{Right.}
    \label{fig:intro_right_fisheye}
  \end{subfigure}

  \begin{subfigure}{0.32\columnwidth}
    \includegraphics[scale=0.3]{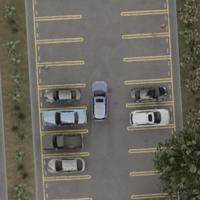}
    \caption{Ground truth.}
    \label{fig:intro_gt}
  \end{subfigure}
  \begin{subfigure}{0.32\columnwidth}
    \includegraphics[scale=0.3]{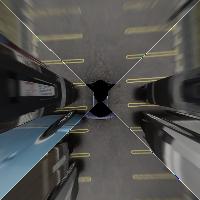}
    \caption{IPM.}
    \label{fig:intro_ipm}
  \end{subfigure}
  \begin{subfigure}{0.32\columnwidth}
    \includegraphics[scale=0.3]{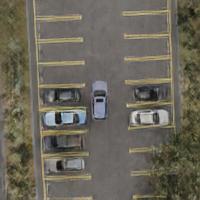}
    \caption{BevGAN.}
    \label{fig:intro_fake}
  \end{subfigure}
  \caption{We propose a geometry-guided generative adversarial framework (BevGAN) that generates a \gls{bev} image from four surround-view fisheye images. Compared to \gls{ipm}(\ref{fig:intro_ipm}), BevGAN fuses surround-view images into a unified \gls{bev} grid where the positioning of each object in the scene is known through a learnt transform. In (\ref{fig:intro_fake}), no distortions are observed and the objects appearances are preserved thanks to GANs capabilities in generating unseen areas, resulting on a scene that is more faithful to the ground truth (\ref{fig:intro_gt}).}
  \label{fig:intro}
\end{figure}

Despite that, images captured by fisheye cameras exhibit strong radial distortions that are particularly intensified with larger fields of view. It falls short in providing an accurate and comprehensive understanding of the distant environment since mapping real-world coordinates onto perspective views alters the objects appearance leading to hindered views and occlusions between objects (see Figure \ref{fig:intro}). 
Moreover, the scarcity of open datasets featuring fisheye images often deters their use in tasks beyond around view montiors, such as perception systems.

Conversely, \gls{bev} perception has proven to tremendously enhance the vehicles perceptual capabilities by using a configuration of six pinhole cameras mounted around the vehicle. \gls{bev} perception provides rich semantic information, including precise objects scaling and positioning, resulting in accurate scene representations. This is particularly pertinent in the context of parking assistance systems where \gls{bev} images are showcased to assist the driver, demanding high fidelity and an accurate representation of the real scene.

Direct acquisition of \gls{bev} images is challenging due to the need for costly equipment (such as drones or helicopters) to properly setup acquisition sensors. Alternatively, current parking assistance systems utilize an established perspective transform called \textit{\gls{ipm}} \cite{ipm}. This transform projects pixels of surround-view images into a flat plane by computing a homography matrix that relies on the camera calibrations. \gls{ipm} images are used in many perception tasks, such as parking slots detection~\cite{Zhang2018,Do2020,wang2023holistic} and \gls{slam} tasks~\cite{ipm_slam}.

One significant drawback of \gls{ipm} lies in its assumption that the world is flat since objects with heights (e.g. vehicles, trees and poles) are severely distorted and thus occlude other objects that are not directly in the camera's line of sight. Additionally, errors in camera calibrations contribute to \gls{ipm}'s failure to seamlessly merge the projected perspective views (see Figure \ref{fig:intro_ipm}).

In commercial vehicles, the coverage range of the \gls{bev} images is limited to a very short distance around the ego-vehicle (i.e., ±5 meters) to diminish image deformations. Consequently, \gls{ipm} is primarily employed for parking applications rather than broader driving scenarios which limits the drivers visibility of their surroundings and prevents them from having a satisfactory user experience \cite{musabini2021park4u}.

This work aims to overcome these challenges and improve the driver experience across both parking and driving scenarios. To the best of our knowledge, this is the first attempt to generate \gls{bev} images using \gls{gan} by exploiting \gls{bev} features that are directly obtained from distorted surround-view fisheye images. Our main contributions are : 
\begin{itemize}
    \item A novel geometry-guided \sloppy \gls{cgan} model referred to as \textit{BevGAN}. The proposed architecture leverages robust mechanisms for features extraction and inherently acquires mappings from individual camera views to infer \gls{bev} features representation. The latter are then transformed into \gls{bev} images all in a \gls{gan}-like framework.

    \item \textit{BevGAN} generates \gls{bev} images of significantly higher quality compared to \gls{ipm} and generative state-of-the-art methods. Furthermore, BevGAN generation capabilities span across diverse driving scenarios, while the \gls{bev} coverage range is expanded to a distance of $\pm 12m$ around the ego-vehicle.
    
\end{itemize}

%% file: paper_sections/related_work.tex
\section{\uppercase{Related Work}}

\subsection{Vision-centric \gls{bev} Perception}

Vision-centric \gls{bev} perception focuses on transforming one or multiple view inputs into \gls{bev} representations that are subsequently used to perform crucial downstream perception tasks (i.e. objects detection, lanes and maps segmentation, etc...). Current literature is divided into two main streams:~geometry-based and network-based transformations \cite{bev_perception_survey}. 

Geometry-based transformations explicitly leverages the geometric properties of physical cameras to establish a natural projection relationship between the views. A pioneering work is \gls{ipm}, as introduced in Section \ref{sec:intro}. It efficiently transforms the views through a homography matrix that is derived from intrinsic and extrinsic parameters of the camera. However, it falls short in meeting the intricacies of real-world driving as it relies on a rigid flat plane assumption that causes noticeable distortions on objects lying above the flat plane (for example vehicles, buildings, pedestrians). 
Despite other attempts to reduce the distortions by performing \gls{ipm} on objects footprint segmentation maps \cite{ogm,bev_stitch} and feature maps \cite{cam2bev} to align with the flat ground assumption, it is still present.

Network-based methods implicitly incorporate camera geometry using neural networks to learn a cross-view mapping \cite{piva,hft}. In particular, transformers-based networks are widely used in dense and sparse perception tasks for their expressiveness \cite{bev_perception_survey}. These methods utilize cross-attention between the \gls{bev} queries and the input image features to transform the views \cite{bev_perception_survey,cvt,ego3d,bartoccioni2022lara,yang2023bevformer}. 

However, capitalizing on the rich \gls{bev} representations to generate \gls{bev} images remains a nascent field of research as we report only one work \cite{6imgto3d} that exploits TriPlane representations to generate \gls{bev} images.

Moreover, only few prior works consider fisheye camera geometry \cite{f2bev} \cite{irish_paper} or use a combination of both fisheye and pinhole cameras \cite{pham2024nvautonet}.

\subsection{Generative Adversarial Networks}

\glspl{gan} were introduced to synthesize new images from a complex, high-dimensional training distribution \cite{gan_dad}. It consists of two networks trained adversarially : a generator $G$ that learns to generate photo-realistic images from a noise vector and a discriminator $D$ that learns to distinguish between the generated and ground truth images.

Many variants of \glspl{gan} use novel networks architectures and loss functions to leverage specific tasks like super-resolution \cite{srgan}, text-to-image translation \cite{stackgan} or images editing \cite{drag_gan}.

Among \acrfull{cgan} applications, image-to-image translation (also called \textit{cross-domain image translation}) achieved prominent success in mapping images of a source domain $X$ to a target domain $Y$. Early endeavors \cite{cyclegan,pix2pix,pix2pixHD} concentrated on transforming aligned source and target domains, where geometrical transformations between the domains views are insignificant. 

Recent approaches \cite{egocentric_video,bridgeGAN} exploit semantic segmentation or geometry information (such as depth or homography estimation) to handle unaligned domains. BridgeGAN \cite{bridgeGAN} generates a \gls{bev} image of a driving scene from a single frontal view image by incorporating the homography image as an intermediate view to a multi-\gls{gan} framework designed such that frontal, homography and bird eye views share the same feature representation. However, this method highly depends on homography view and distortions are still present. A video-to-video translation model \cite{egocentric_video} was also introduced to generate \gls{bev} driving sequences from egocentric RGB videos using an additional branch that estimates the optical flow map to ensure temporal consistency between the generated frames. However, this method produces blurrier images over time due to accumulated generations errors and some inconsistencies related to global structure of the scene are also reported.

Shifting to semantic-guided approaches, the generator in \cite{xfork_seq,panogan} is forked to produce both target-view images and segmentation maps to learn rich semantic features through the optimization of alignment losses. In \cite{crossMLP,lggan,selectionGan,pi_trans}, the generator is conditioned by real target-view segmentation maps to learn shared features that progressively align domains. Overall, semantic-guided frameworks mostly depend on target-view segmentation maps at inference time or have heavy, complex architectures that hardly learn efficient mappings between the views.

To date, none of the existing methods handle fisheye images and multiple surround-view images fusion. In this work, we formulate our task as a cross-view image-to-image translation task and propose a geometry-based model that involves four surround-view fisheye images (i.e. front, rear, left and right fisheye images). Instead of relying on hard geometry transforms, it learns an estimate of the 3D objects locations in the scene to construct pertinent \gls{bev} mappings. The generative capabilities of our model allow to translate these mappings into a \gls{bev} image that faithfully represents the scene.

%% file: paper_sections/methodology.tex
\section{\uppercase{Methodology}}

\subsection{The Proposed Cross-view Transformers-based \gls{gan}}
Our goal is to generate a high-fidelity \gls{bev} image considering a set of four surround-view fisheye images $(\mathbf{I_k} \in \mathbb{R}^{W \times H \times 3})_{k=1}^4$ each having a corresponding camera intrinsics matrix $\mathbf{K_k} \in \mathbb{R}^{3 \times 3}$, extrinsic rotation matrix $\mathbf{R_k} \in \mathbb{R}^{3 \times 3}$ and translation vector $\mathbf{t_k} \in \mathbb{R}^3$ relative to the center of the ego-vehicle.

To accomplish that, we introduce a novel geometry-guided cross-view image-to-image translation GAN architecture, referred to as BevGAN. Using cameras calibration and attention mechanisms, it implicitly models geometrical transformations between the views to produce rich \gls{bev} features representation. 

\begin{figure*}[!htb]
    \centering
    \includegraphics[width=1.0\linewidth]{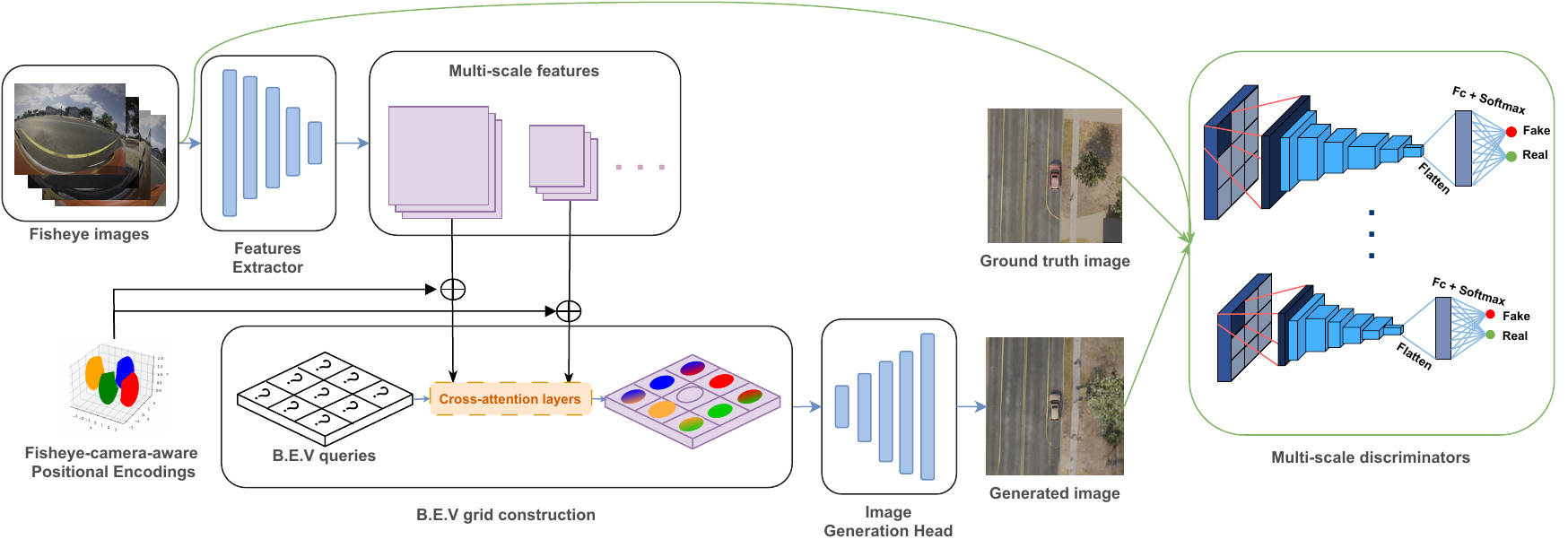}
  \caption{\textbf{BevGAN architecture overview}. Image features across multiple resolutions are extracted from surround-view fisheye images. Combined with Positional encodings (see Figure \ref{fig:pos_embed}) obtained from cameras position and intrinsics, the \gls{bev} grid is constructed through a serie of cross-attention layers and passed to the decoder to generate the final \gls{bev} image. The \gls{bev} image along with ground truth image are given to multi-scale discriminators for the discrimination process.}    \label{fig:cvtgan_archi}
\end{figure*}

BevGAN overall architecture is presented in Figure \ref{fig:cvtgan_archi}. It comprises multi-scale discriminators and a transformers-based generator designed with an encoder and decoder built upon cross-view transformer \cite{cvt} and Pix2PixHD \cite{pix2pixHD} frameworks respectively. 

The key elements of BevGAN are outlined in the following sections.

\subsubsection{\gls{bev} Grid Construction}
\label{sec:cvt} 
\gls{bev} grid representations are constructed by adapting the dense query-based encoder of Cross-view Transformers ~\cite{cvt} to take input images acquired from four fisheye cameras, instead of the original six pinhole cameras. 


First, a features extractor builds up multi-scale features $\phi_{k}$ for each input image (see Figure ~\ref{fig:cvtgan_archi}) \cite{cvt}. Two different resolutions are considered, each processed independently to be passed into a cross-view attention mechanism. The latter matchs up a \gls{bev} representation with input images features by implicitly modeling the geometry transformation between the views.

Starting from the lowest resolution, learnt \gls{bev} embeddings are refined through the projection of higher resolutions to better estimate the 3D location of each object in the scene.

\subsubsection{Fisheye-camera-aware Positional Encoding} 
\label{sec:fisheye_calibs}
For each image coordinate $x_i^{(I)}$, the angle of incidence $\alpha_{k,i}$ emanating from each fisheye camera lens is computed based on its distance $r_{k,i}$ from the principal point (center of projection) and the radial distortions coefficients of each camera $(c_{k,l})_{l=1}^4$. 

\begin{equation}
    r_{k,i} = c_{k,1} \alpha_{k,i} + c_{k,2} \alpha_{k,i}^2 + c_{k,3} \alpha_{k,i}^3 + c_{k,4} \alpha_{k,i}^4 
    \label{equa:r_alpha} 
\end{equation}

\begin{figure}[tb]
  \centering
  \begin{subfigure}{0.32\columnwidth}
    \includegraphics[width=\textwidth]{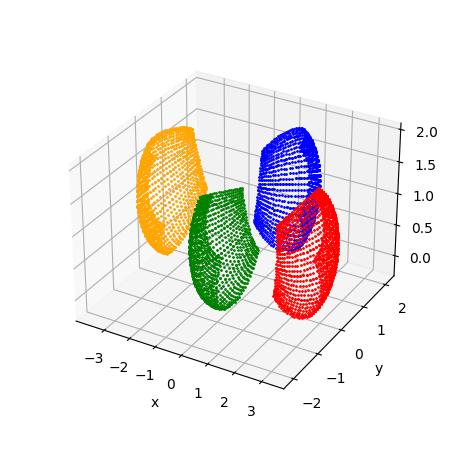}
    \caption{Side view.}
    \label{fig:pos_embed_v1}
  \end{subfigure}
  \begin{subfigure}{0.32\columnwidth}
    \includegraphics[width=\textwidth]{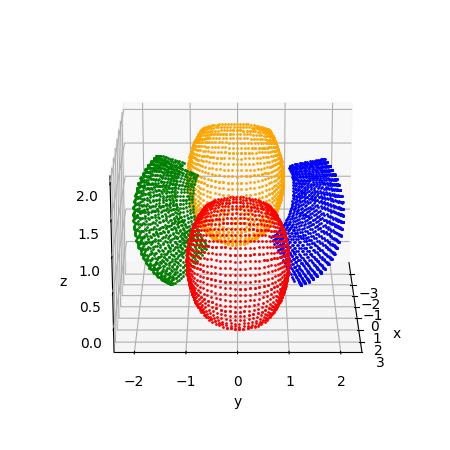}
    \caption{Front view.}
    \label{fig:pos_embed_v2}
  \end{subfigure}
  \begin{subfigure}{0.32\columnwidth}
    \includegraphics[width=\textwidth]{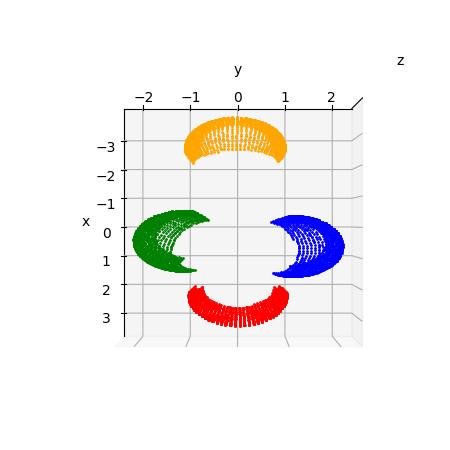}
    \caption{Top view.}
    \label{fig:pos_embed_v3}
  \end{subfigure}

  \caption{A multi-view 3D visualization of fisheye-camera positional encodings derived from a single-frame scene. The vehicle's center is positioned at pixel coordinates $(0,0)$ and the z-axis depicts height above ground level. The positional encoding of each camera is represented by a color : red for front camera, yellow for rear camera, blue for left camera and green for right camera.}
  \label{fig:pos_embed}
\end{figure}

Equation \ref{equa:r_alpha} depicts the relationship between the angle of incidence $\alpha_{k,i}$ and the distance $r_{k,i}$ following the Polynomial
FishEye Transform (PEFT). The computed polynomial root, $\alpha_{k,i}$, encodes the depth information of a new world coordinate. The latter is multiplied by the inverse of the camera extrinsic rotation matrix $R_k$ and translation vector $t_k$ to obtain the direction vector $d_{k,i}$ which represents a fisheye camera positional encoding of the image coordinate $x_i^{(I)}$. Figure \ref{fig:pos_embed} illustrates a multi-view 3D visualization of the fisheye camera positional encodings derived from a single-frame scene.

The direction vector $d_{k,i}$ is encoded, using an MLP shared across all $k$ views, into a D-dimensional positional embedding $\delta_{k,i} \in \mathbb{R}^{128}$. 

\subsubsection{Image Generation Head}
\label{sec:decoder} 
The proposed decoder is constructed upon the global generator of Pix2PixHD \cite{pix2pixHD} which has proven to be effective for high-resolution image-to-image translation and style transfer tasks \cite{style_transfer}. It consists of a sequence of 9 residual blocks followed by a transposed convolutional back-end (which is composed of 3 blocks of $3\times3$ \sloppy convolution of stride $\frac{1}{2}$, instance normalization and ReLU layers).

\subsubsection{Multi-scale Discriminators}
\label{sec:discri}

In order to generate coherent scene representation with finer details, it is necessary to design a discriminator that has a large receptive field. Inspired by previous works \cite{pix2pixHD,mscgan}, we adopt multi-scale discriminators which comprise three identical convolutional PatchGAN classifiers \cite{pix2pix} that operate at different scales. For each discriminator $D_k, k = \{1,2,3\}$, we downsample input images by a factor of $2^{k-1}$.


\subsection{Optimization Scheme}
\label{subsec:opti}


Three optimization loss functions are considered in BevGAN : i) a least-square adversarial loss $L_{lsgan}$ \cite{lsgan} , ii) a feature matching loss $L_{FM}$ \cite{pix2pix} and iii) a VGG perceptual loss $L_{VGG}$ \cite{pix2pix}. The generator $G$ and discriminators $D_k, k = \{1,2,3\}$ are alternately optimized according to the following optimization problem : 
\begin{equation}
\begin{aligned}
L_{BevGAN} =  arg \, \underset{G,D}{min}\sum_{k=1}^{3}   L_{lsgan}(G,D_k) + \\ \lambda ( \sum_{k=1}^{3} L_{FM}(G,D_k)
+ L_{VGG}(G))
\end{aligned}
\label{equa:global_loss}
\end{equation}
where $\lambda$ controls the importance given to the visual losses $L_{FM}$ and $L_{VGG}$. 



%% file: paper_sections/experiments.tex
\section{\uppercase{Experiments}}


\subsection{Parallel Domain Dataset }

The dataset used in this work was procedurally generated using the synthetic data platform developed at Parallel domain \cite{pdd}. To ensure visual diversity in the images, three different scenario types were generated:

\begin{enumerate}
    \item Highway scenario
    \item Urban scenario with high pedestrian density
    \item  Parking scenarios with the following parking slot variations : 
    \begin{itemize}
        \item Angled parking slots
        \item Parallel parking slots
        \item Perpendicular slots
    \end{itemize}
\end{enumerate}

\begin{figure}[!htb]
  \centering
  \belowcaptionskip1ex
  \begin{subfigure}{0.3\columnwidth}
    \includegraphics[scale=0.31]{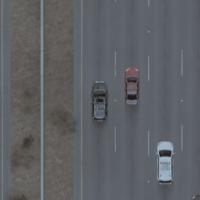}
    \caption{Highway.}
    \label{fig:highway_scene}
  \end{subfigure}
  \begin{subfigure}{0.3\columnwidth}
    \includegraphics[ scale=0.31]{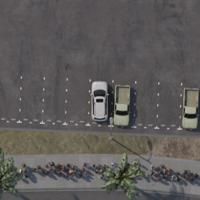}
    \caption{Urban.}
    \label{fig:urban_scene}
  \end{subfigure}
  \begin{subfigure}{0.3\columnwidth}
    \includegraphics[scale=0.31]{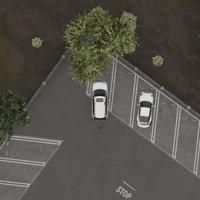}
    \caption{Angled.}
    \label{fig:angled_parking_scene}
  \end{subfigure}
  
   \begin{subfigure}{0.3\columnwidth}
    \includegraphics[scale=0.31]{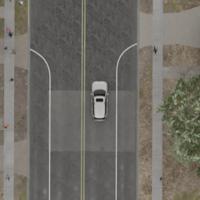}
    \caption{Parallel.}
    \label{fig:parallel_parking_scene}
  \end{subfigure}
  \begin{subfigure}{0.3\columnwidth}
    \includegraphics[scale=0.31]{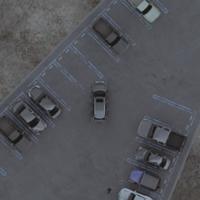}
    \caption{Perpendicular.}
    \label{fig:perpendicular_parking_scene}
  \end{subfigure}

  \caption{Illustration of \gls{bev} samples from each scene type of Parallel Domain dataset. }
  \label{fig:pdd_scenes}
\end{figure}

Each scenario contains high fidelity renderings (and all the associated annotations) for four surround-view cameras and a \gls{bev} camera viewing the scene orthogonally as illustrated in Figure \ref{fig:pdd_scenes}.



 \begin{table*}[!htb]
 \small
  \caption{Training and test sets splitting scheme for Parallel Domain Dataset.}
  \label{tab:splitting_scheme}
  \centering
    \setlength\tabcolsep{3pt}
    \begin{tabular}{cccccc}
    \cmidrule(lr){4-6}
    \multirow{2}{*}{Scenes} & \multirow{2}{*}{Highway}  &  \multirow{2}{*}{Urban} & \multicolumn{3}{c}{Parking} \\
    \cmidrule(lr){4-6}
      &  &    & Angled  & Parallel & Perpendicular \\ \midrule
    Training set images & 5350 &  6850 & 6720   & 8625 & 5350   \\
    Test set images & 650 & 650  & 745   & 975 & 650   \\
    \bottomrule
    Total &6000 & 7500   & 7465  & 9600 & 6000 \\   
    \end{tabular}%
\end{table*}

\subsection{Evaluation Metrics}
\label{subsec:evaluation_metrics}

Drawing from previous works \cite{panogan,pi_trans,lggan,xfork_seq,bridgeGAN,crossMLP}, the following quantitative metrics have been selected to assess the quality of the generated images.

\begin{itemize}
    \item \textbf{\gls{psnr}} operates at the pixel-level. It is defined as the ratio between the maximum of a signal f and the power of corrupting noise that affects the fidelity of its representation.  
    
    \item \textbf{\gls{msssim}}\cite{ssim} value ranges from 0 to 1.
\gls{msssim} compares two images patches at multiple scales based on their luminance, contrast and structure.
    \item \textbf{\gls{sd}} measures the similarity between real and generated images in terms of sharpness by computing the difference between their gradients.
    \item \textbf{\gls{lpips}} computes the difference between the feature maps patches of the real and generated images extracted at different layers of a pre-trained model (a VGG-network, AlexNet or SqueezeNet...) using L1-distance.
    \item \textbf{\gls{fid}}\cite{fid} uses frechet distance to measure differences in density between two distributions at the deepest layers of an Inception-v3 classifier.
\end{itemize}

\subsection{Implementation Details}


In all experiments, we use an \textit{EfficientNet-V2 Medium} \cite{efficientnet} as the features extractor and set the weight $\lambda=10$ (see Equation \ref{equa:global_loss}). Other networks parameters remain unchanged. BevGAN is trained on a \textit{40G NVIDIA A100 GPU} for $80$ epochs following the splitting scheme established in Table \ref{tab:splitting_scheme}. We use AdamW optimizer and the one-cycle learning rate scheduler \cite{one_cycle_lr} with a learning rate of $10^{-3}$ for both generator and discriminators. The batch size is set to 9 which is the largest size that the model can accommodate within the GPU capacity.

Surround-view fisheye images are resized to $640 \times 528$ and \acrshort{bev} images are cropped and resized such that it covers an area of $\pm 12m$ around the ego-vehicle with a corresponding pixels resolution of $200 \times 200$ for a \gls{bev} grid size of $25 \times 25$.


\subsection{Results}

\subsubsection{State-of-the-art Comparison}

The proposed BevGAN is compared to three methods : IPM, Pix2PixHD and PanoGAN. \gls{ipm} is the cutting-edge method deployed in parking assistance and monitoring systems to transform multiple inputs into a single \gls{bev} image. 

Pix2PixHD originally generates high-resolution images from a single input of a different domain (for example, edges-to-image or labels-to-image translation \cite{pix2pixHD}). Because BevGAN employs similar decoder and discriminators, contrasting the two models gives an assessment of the transformer-based encoder ability to construct a detailed \gls{bev} grid.

On the other hand, PanoGAN is the state-of-the-art method for cross-view image-to-image translation. It is designed to handle more significant geometrical transformations since it synthesizes a panorama image from a single \gls{bev} image.

Pix2PixHD and Panogan are adapted and trained on Parallel Domain dataset following the training scheme in \ref{tab:splitting_scheme}, using the same hyper-parameters as set in their respective papers. Both models initially take one single input image. To accommodate to our task, the four fisheye images were arranged in a 2 by 2 grid then fed to the models as a single input.

\paragraph{Quantitative Evaluation}

 The quantitative evaluation results obtained on Parallel Domain dataset are presented in Table \ref{tab:kpi_pdd}. It is noticeable that BevGAN achieves the best scores on all presented metrics. In comparison to \gls{ipm}, an improvement of $+ 6.2 db$ on \acrshort{psnr}, $+170\%$ on \acrshort{msssim} and $+22\%$ on \acrshort{sd} is observed. Moreover, BevGAN outperforms both Multi-input PanoGAN and Multi-input Pix2PixHD by a large margin as we report an improvement of $+ 2.66 db$ and $+ 1.87 db$ on \acrshort{psnr} and $+35\%$ and $+20\%$ on \acrshort{msssim} respectively. These results indicate that BevGAN is able to produce \gls{bev} images with higher quality than other leading methods. Scores achieved on high-level evaluation metrics (\acrshort{lpips} and \acrshort{fid}) demonstrate the expressiveness of the \acrshort{bev} representations obtained with BevGAN as it allows the generation of diverse, high-quality images.

Table~\ref{tab:kpi_pdd_per_scene} presents quantitative evaluation of BevGAN on Parallel Domain dataset for each scene type. It is worth mentioning that BevGAN performs better on highway scenes in contrast to urban and parking scenes. In fact, parking and urban scenes simulate more complex and detailed environments, featuring high pedestrians density in urban areas and a variety of parking slot types and markings in parking scenarios (see Figure~\ref{fig:pdd_scenes}). Moreover, only a small number of scenes include challenging conditions (like night and snow scenes). Plus, these scenes are predominant in parking scenarios making it difficult for the model to effectively learn their characteristics.

\begin{table*}[tb]
  \caption{Quantitative evaluation of BevGAN against state-of-the-art methods on Parallel Domain Dataset. }
  \label{tab:kpi_pdd}
  \centering
  \setlength\tabcolsep{3pt}
  \begin{tabular}{@{}cccccc@{}}
    \toprule
    Method & PSNR $(\uparrow)$ & MS-SSIM $(\uparrow)$  & LPIPS $(\downarrow)$ & SD $(\downarrow)$& FID $(\downarrow)$\\
    \midrule
     \gls{ipm} & 17.14 & 0.30 & 0.47  & 0.22 & 249.46\\
      Multi-input PanoGAN & 20.68 & 0.60 & 0.40 & 0.23 & 176.80 \\
     Multi-input Pix2PixHD &  21.47 & 0.67 & 0.29 & 0.20 & 114.33\\
    BevGAN (ours) & 23.34 & 0.81 & 0.17 & 0.18 & 52.7\\
  \bottomrule
  \end{tabular}
\end{table*}

\begin{table*}[tb]
  \caption{Quantitative evaluation of BevGAN on Parallel Domain Dataset based on scenes type.
  }
  \label{tab:kpi_pdd_per_scene}
  \centering
  \setlength\tabcolsep{3pt}
  \begin{tabular}{@{}c|c|ccccc@{}}
    \toprule
    \multicolumn{2}{c|}{Scenes} & PSNR $(\uparrow)$ & MS-SSIM $(\uparrow)$  & LPIPS $(\downarrow)$ & SD $(\downarrow)$& FID $(\downarrow)$\\
    \hline
       \multicolumn{2}{c|}{Urban}&  23.11 & 0.8 & 0.18 & 0.23 & 89.29 \\
     \hline
    \multicolumn{2}{c|}{Highway} & 25.54 & 0.85 & 0.13 & 0.13 & 42.00\\
    \hline
    \multirow{3}{*}{Parking}  & Angled  & 23.5 & 0.81  & 0.19 & 0.20 & 89.75 \\ \cline{2-7}
       & Parallel &  23.26 & 0.83 & 0.19 & 0.14 & 113.87 \\ \cline{2-7}
      & Perpendicular & 21.75 & 0.82 & 0.17 & 0.13 & 116.30 \\
  \bottomrule
  \end{tabular}
\end{table*}

\paragraph{Qualitative Evaluation}

\begin{figure*}[!htb]
  \centering
  \belowcaptionskip1ex
  
  \begin{subfigure}{0.19\linewidth}
    \includegraphics[width=\textwidth]{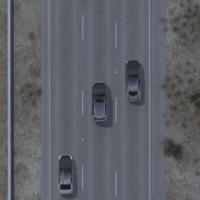}
      \includegraphics[width=\textwidth]{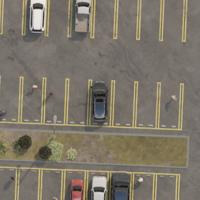}
      \includegraphics[width=\textwidth]{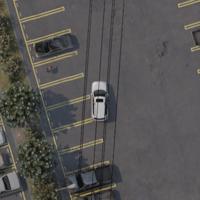}
      \includegraphics[width=\textwidth]{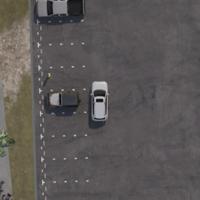}
       \includegraphics[width=\textwidth]{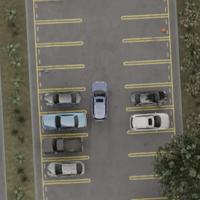}
    \caption{GT.}
    \label{fig:res_gt}
  \end{subfigure}  
  \begin{subfigure}{0.19\linewidth}
    \includegraphics[width=\textwidth]{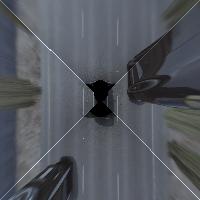}
    \includegraphics[width=\textwidth]{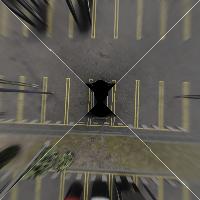}
    \includegraphics[ width=\textwidth]{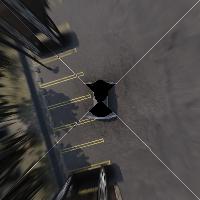}
     \includegraphics[ width=\textwidth]{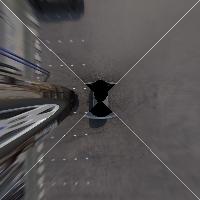}
      \includegraphics[ width=\textwidth]{images/introduction/pedestrian_scene_P000015_00705_BEV.jpg}
    \caption{IPM.}
    \label{fig:res_ipm}
  \end{subfigure}
  \begin{subfigure}{0.19\linewidth}
    \includegraphics[width=\textwidth]{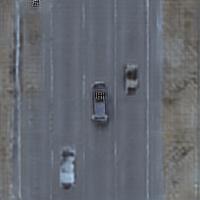}
     \includegraphics[width=\textwidth]{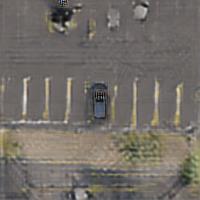}
     \includegraphics[width=\textwidth]{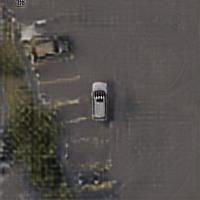}
       \includegraphics[width=\textwidth]{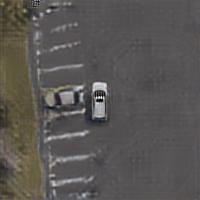}
        \includegraphics[width=\textwidth]{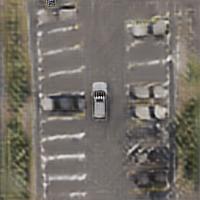}
    \caption{PanoGAN.}
    \label{fig:res_panogan}
  \end{subfigure}
   \begin{subfigure}{0.19\linewidth}
    \includegraphics[width=\textwidth]{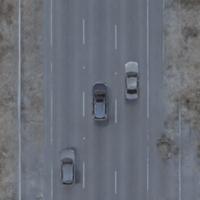}
     \includegraphics[width=\textwidth]{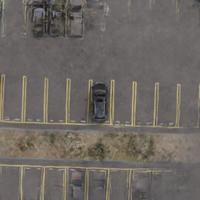}
     \includegraphics[width=\textwidth]{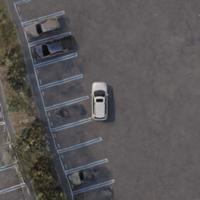}
        \includegraphics[width=\textwidth]{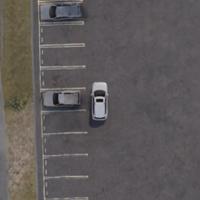}
         \includegraphics[width=\textwidth]{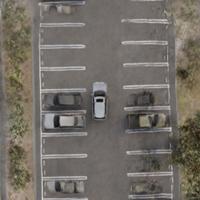}
    \caption{Pix2PixHD.}
    \label{fig:res_pix2pix}
  \end{subfigure}
  \begin{subfigure}{0.19\linewidth}
    \includegraphics[width=\textwidth]{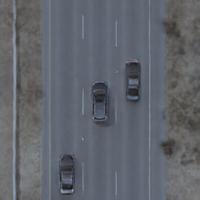}
     \includegraphics[width=\textwidth]{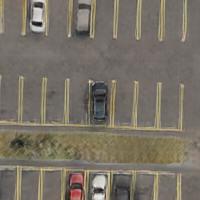}
     \includegraphics[width=\textwidth]{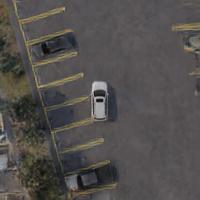}
     \includegraphics[width=\textwidth]{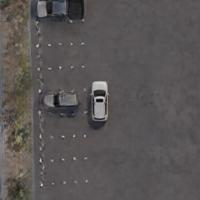}
       \includegraphics[width=\textwidth]{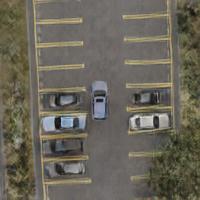}
    \caption{BevGAN.}
    \label{fig:res_bevgan}
  \end{subfigure}
  
  \caption{Qualitative comparison between different methods on Parallel Domain dataset. From left to right : Ground Truth, IPM, Multi-input PanoGAN, Multi-input Pix2PixHD and BevGAN (ours). The proposed BevGAN generates more realistic results with finer details on all scenes settings compared to other state-of-the-art methods.}
  \label{fig:res}
\end{figure*}

Figure \ref{fig:res} illustrates qualitative results obtained with leading methods on various scenes of Parallel Domain dataset. It is observable that BevGAN produces more realistic \gls{bev} images across all scenarios closely matching the corresponding ground truth images. Compared to \gls{ipm}, all generative methods provide distortion-free representations of the generated objects. Although, BevGAN is able to identify all objects in the scene and represents them more accurately in terms of shape, color, and sharpness.This holds true even in complex scenarios (see row 2 and 5) where textured objects with varied sizes (vehicles, pedestrians, etc...) and various road and parking slots markings, are present. Furthermore, BevGAN synthesizes a scene where invisible regions (ie. regions that are originally invisible in surround-view images) are consistent with respect to the visible parts of the scene (see the vehicles roofs, vehicles occluded by the blue vehicle in row 5).

\subsubsection{Ablation Study}

An ablation study was conducted on Parallel Domain dataset
to assess the effectiveness of the proposed BevGAN model. Table \ref{tab:ablation} provides a quantitative comparison of various BevGAN variants. \textit{Variant A} includes the generator only, which is trained in a supervised manner using input fisheye images and corresponding \gls{bev} images. In this configuration, the optimization focuses solely on minimizing the VGG loss since that both adversarial and FM losses depend on the discriminator (see Equation \ref{equa:global_loss}). Compared to this variant, BevGAN demonstrates a significant increase in performances on all evaluation metrics with a difference of $4.58 db$ in PSNR and a increase of $+21\%$ in MS-SSIM. These results confirm that the use of a generative model is more adequate for the task.

The two remaining variants (\textit{variants B and C}) include both the generator and discriminator. They evaluate the impact of each visual loss on the quality of the generated images by employing only one visual loss at a time. Results from \textit{Variant B} indicate that adding the FM loss substantially improves the performances. Although adding VGG loss also improves the results, its effect is less pronounced compared to the feature matching loss, as observed from evaluation results of \textit{Variant C}.

\begin{table*}[tb]
  \caption{Ablation study of the proposed BevGAN on Parallel Domain Dataset.}
  \label{tab:ablation}
  \centering
  \setlength\tabcolsep{3pt}
  \begin{tabular}{@{}ccccccc@{}}
    \toprule
    Variant & Description & PSNR $(\uparrow)$ & MS-SSIM $(\uparrow)$  & LPIPS $(\downarrow)$ & SD $(\downarrow)$& FID $(\downarrow)$\\
    \midrule
     A & generator + VGG & 18.76 & 0.67  &  0.32  & 0.18  & 108.82 \\

      B & generator + discriminator + VGG  & 21.5 &  0.72 & 0.23 &  0.20 & 67.20   \\
      C & generator + discriminator + FM & 22.65  & 0.77  & 0.22   & 0.19  & 83.12 \\
     
     BevGAN & generator + discriminator + all losses & 23.34 & 0.81 & 0.17 & 0.18 & 52.7\\
  \bottomrule
  \end{tabular}
\end{table*}

\subsubsection{Generalization Ability}

\begin{figure}[!htb]
    \centering
    \belowcaptionskip1ex
    \begin{subfigure}{0.5\linewidth}
        \includegraphics[height=1.2in]{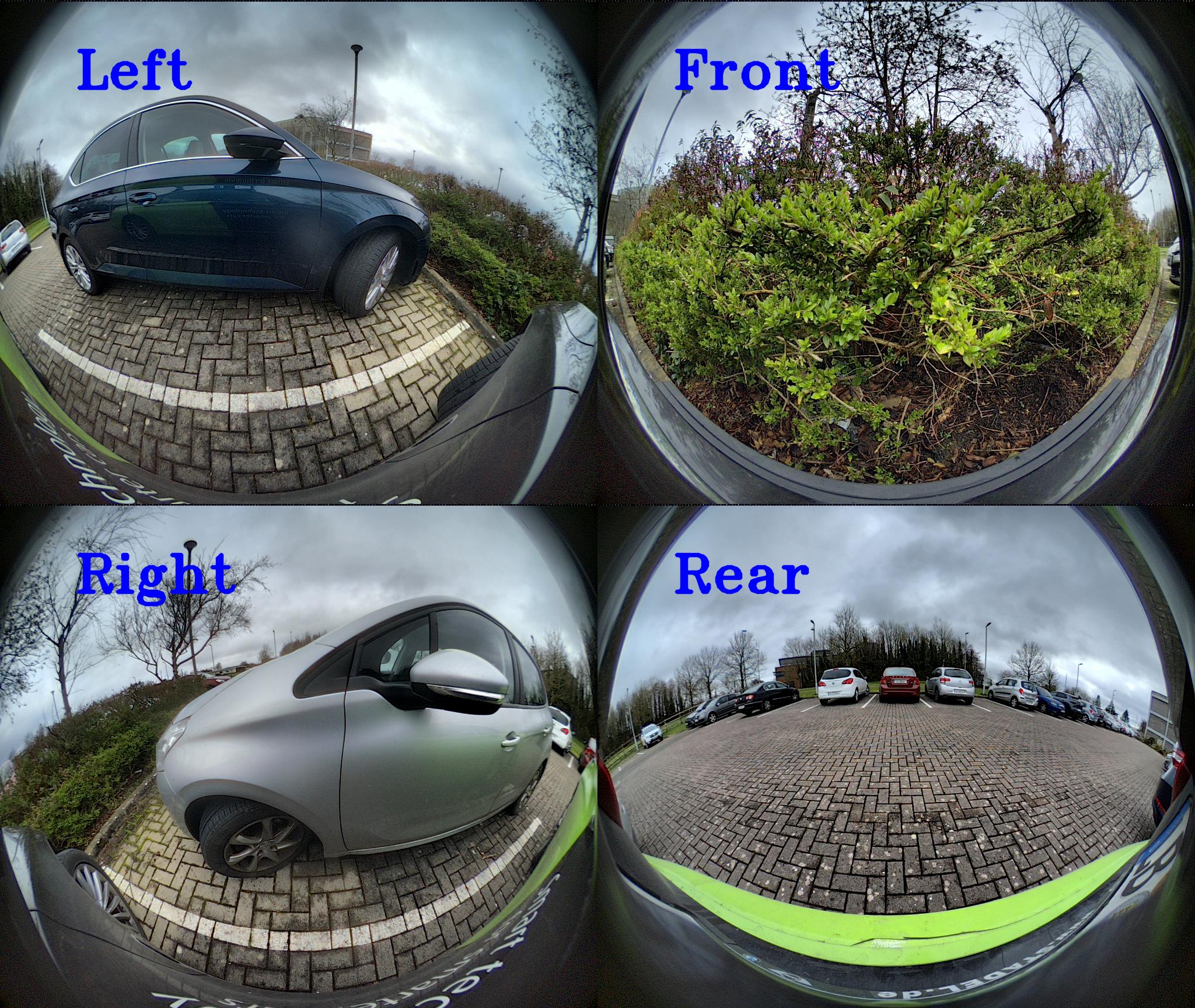}
        \caption{Fisheye.}
    \end{subfigure}
   \begin{subfigure}{0.45\linewidth}
   \includegraphics[height=1.2in]{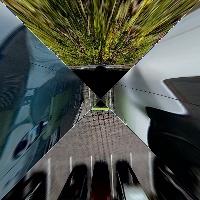}
       \caption{IPM.}
   \end{subfigure}
  
     \begin{subfigure}{0.42\linewidth} \includegraphics[height=1.2in]{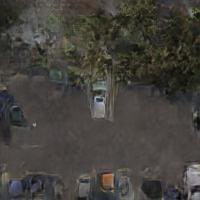}\label{fig:zero_shot:bevgan}
     \caption{BevGAN.}
    \end{subfigure}
    \begin{subfigure}{0.42\linewidth}
    \includegraphics[height=1.2in]{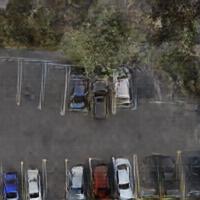}
    \caption{\textit{$BevGAN^\dagger$}.}
    \end{subfigure}
    \caption{Example of zero-shot inference of BevGAN on real-world fisheye images.}
    \label{fig:zero_shot}
\end{figure}

Given the non-existence of a publicly available dataset containing paired real-world surround-view fisheye and corresponding \gls{bev} images, all prior experiments were conducted on Parallel Domain's synthetic dataset. When transitioning to real-world images, the current implementation of BevGAN shows poor generalization capabilities (see Figure \ref{fig:zero_shot}). Since that direct training or fine-tuning on a real dataset is not feasible, we chose to retrain our model using the following data augmentations to improve its generalization capabilities.

\begin{itemize}
    \item Image-level data augmentations : image dropout with a probability $ p \in [0.0, 0.01]$, sharpening, change in brightness and hue channels.
    \item Roll rotations of one degree per camera.
    
    \item \gls{bev} Flip Left/Right and rotations of fixed degrees ($90^{\circ}$ , $180^{\circ}$  and $270^{\circ} $) on yaw axis with a probability of 0.8.
\end{itemize}

\begin{figure}
\centering
\belowcaptionskip1ex
\begin{subfigure}{0.355\columnwidth}
    \includegraphics[scale=0.037]{images/results/7S-LBVS730.YUV.DAT.20230221.120033_combined_61.jpg}
    \includegraphics[scale=0.037]{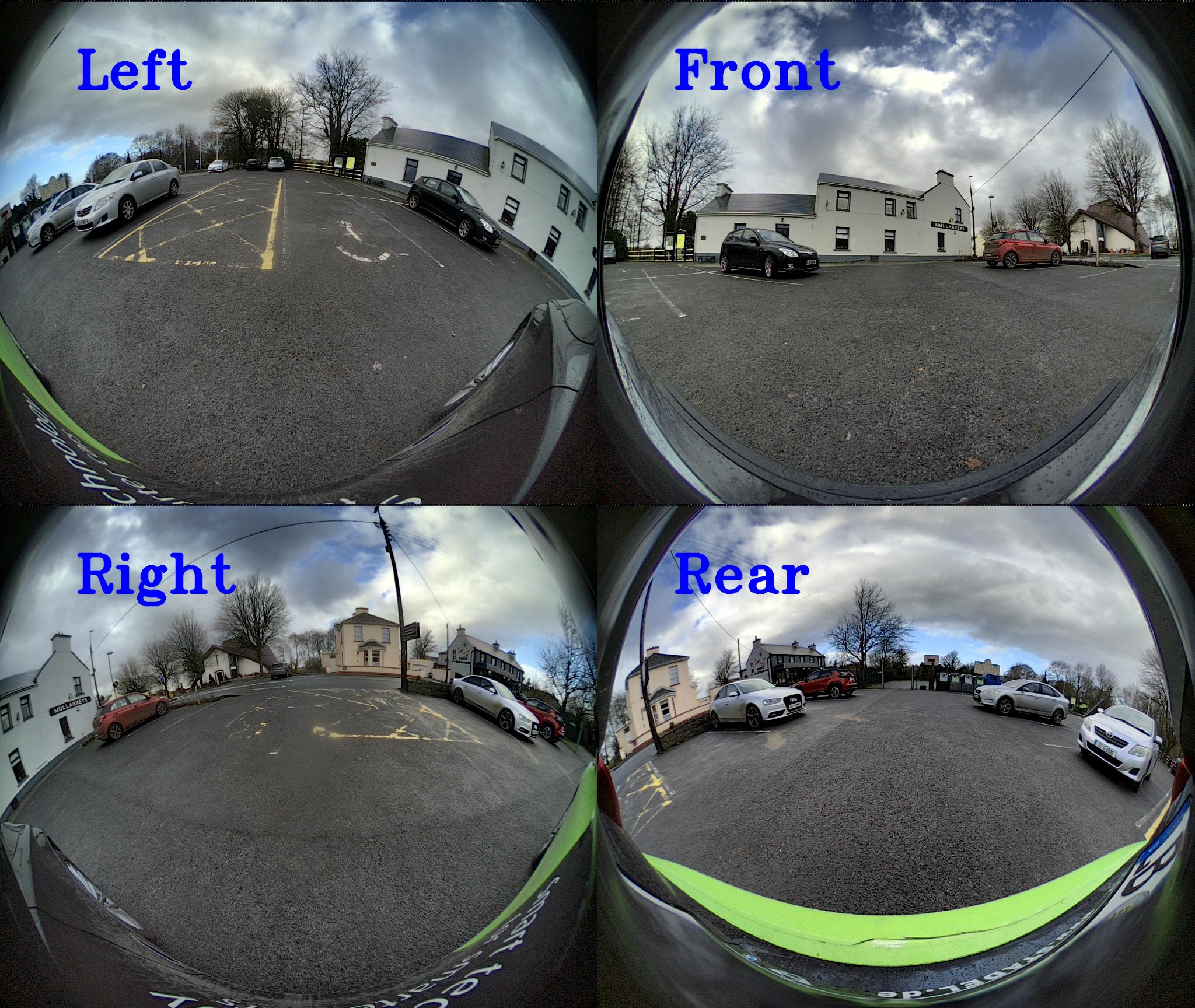}
      \includegraphics[scale=0.037]{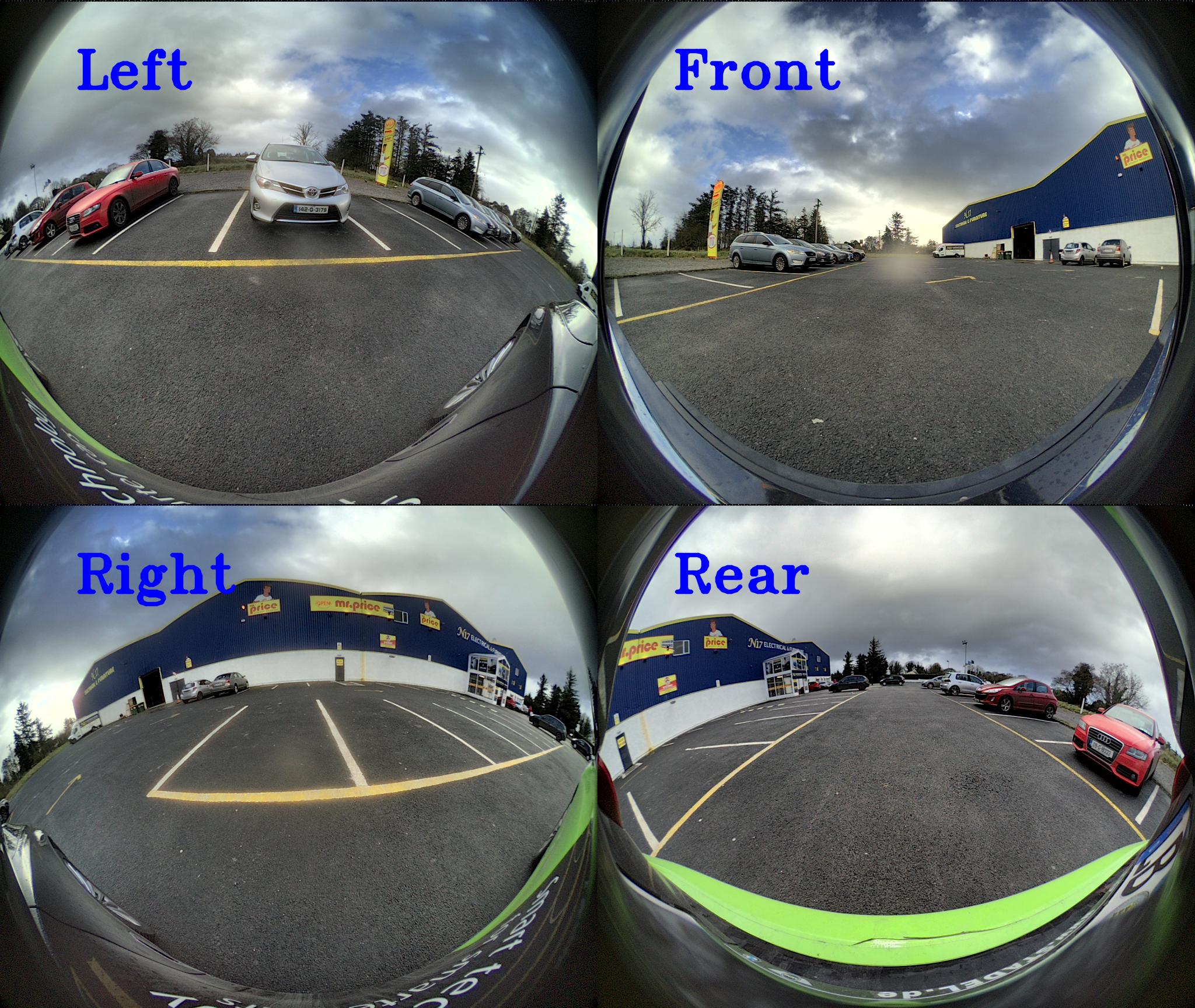}
        \includegraphics[scale=0.037]{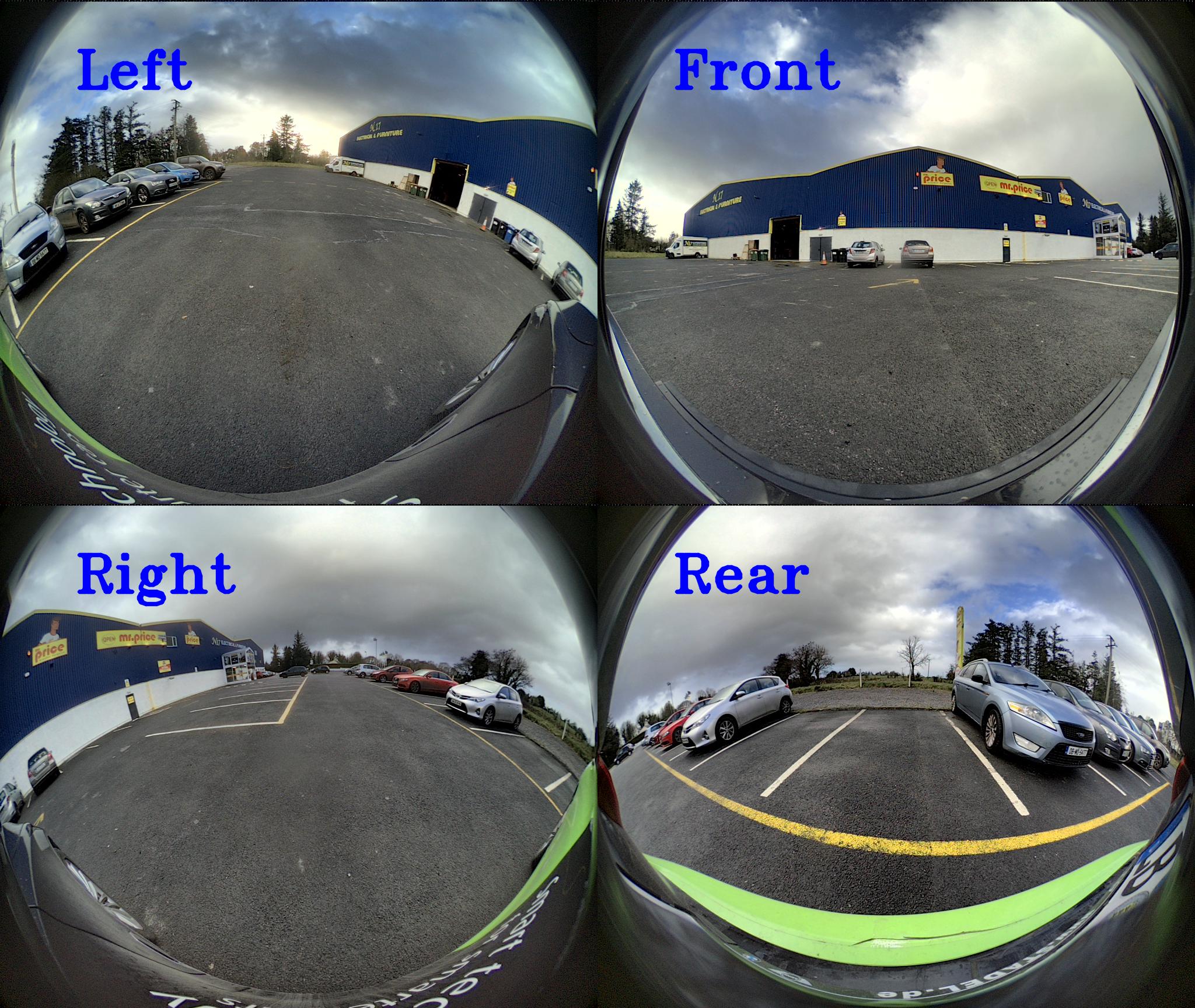}
        \includegraphics[scale=0.037]{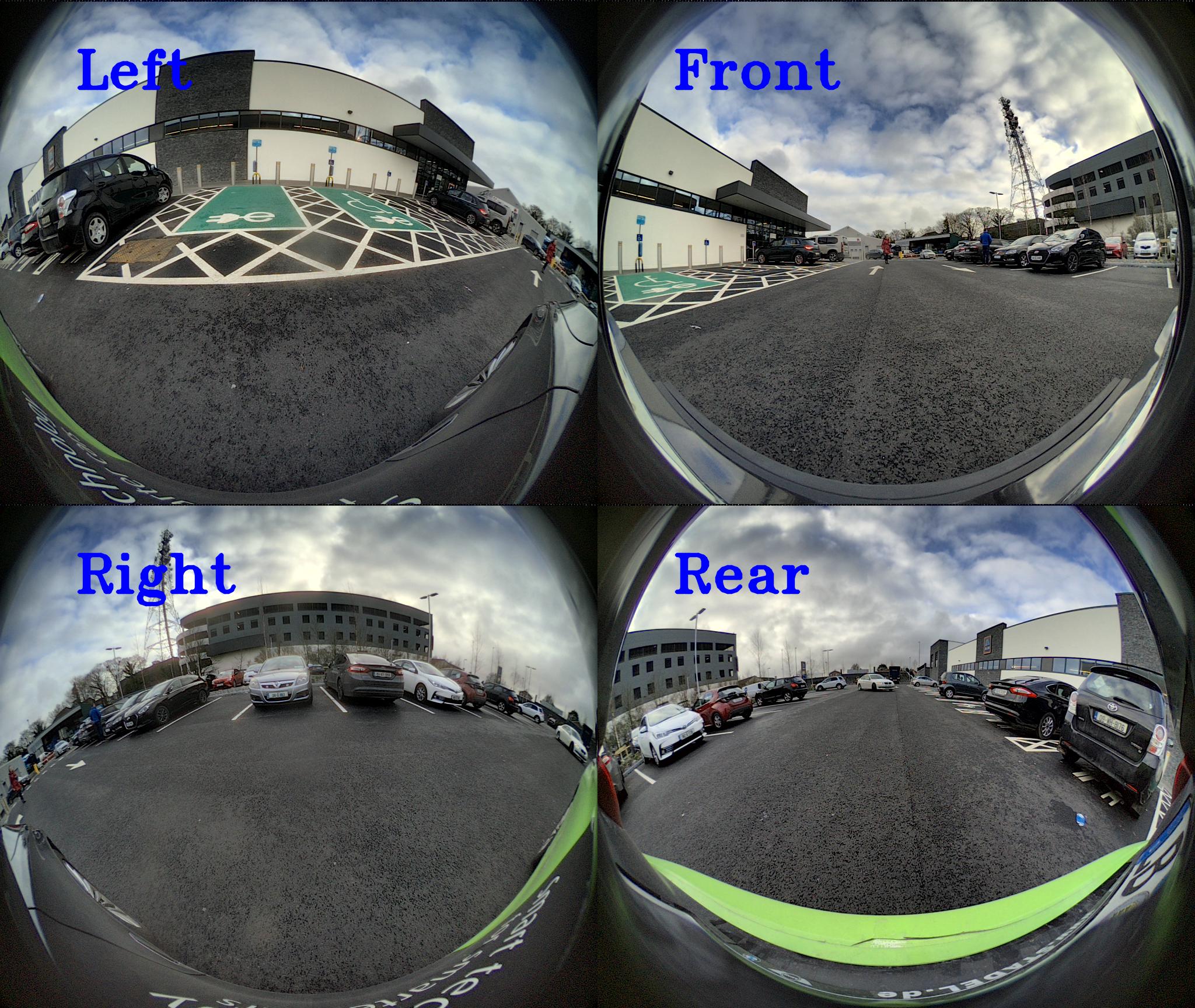}
         \includegraphics[scale=0.037]{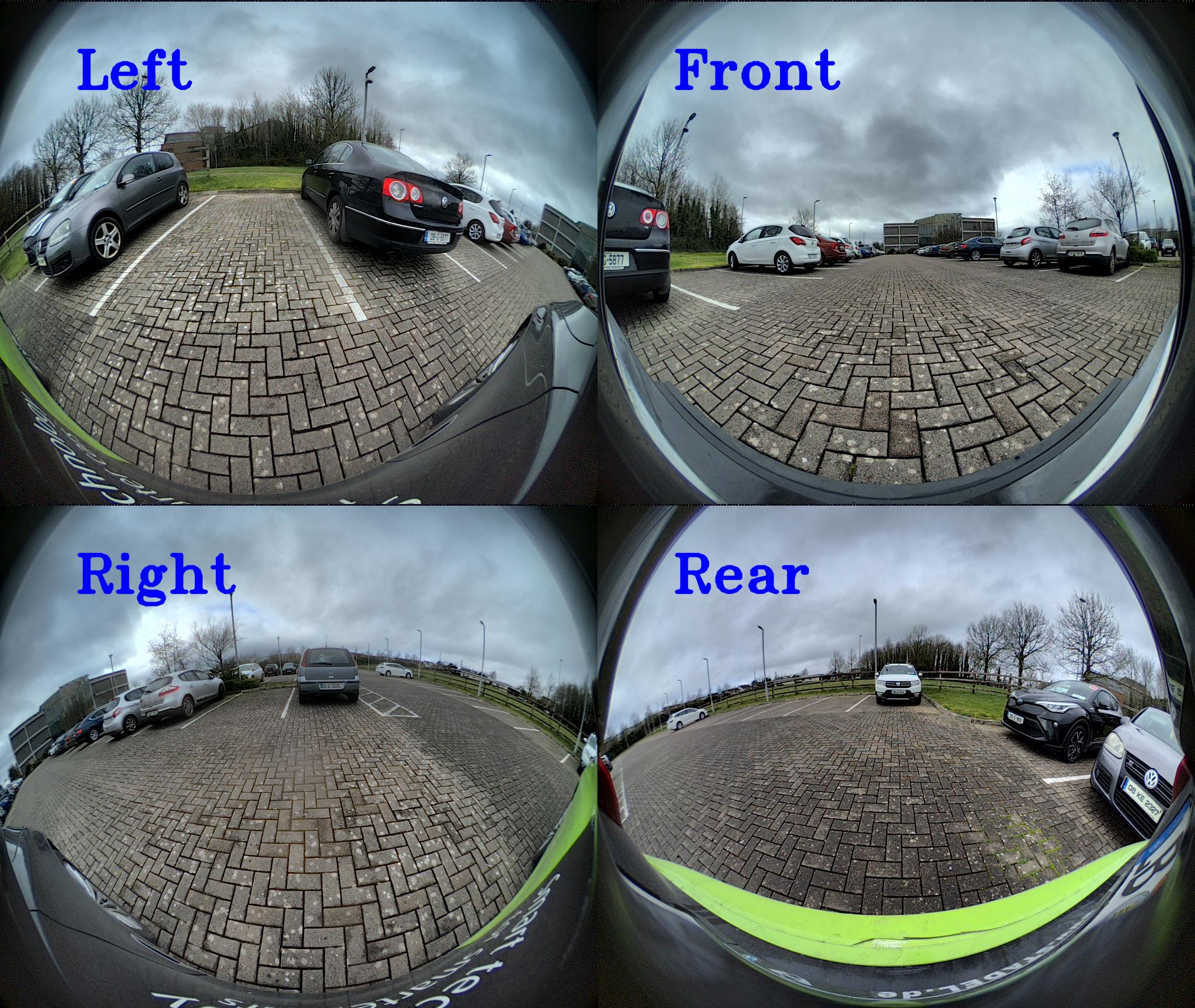}
        \includegraphics[scale=0.037]{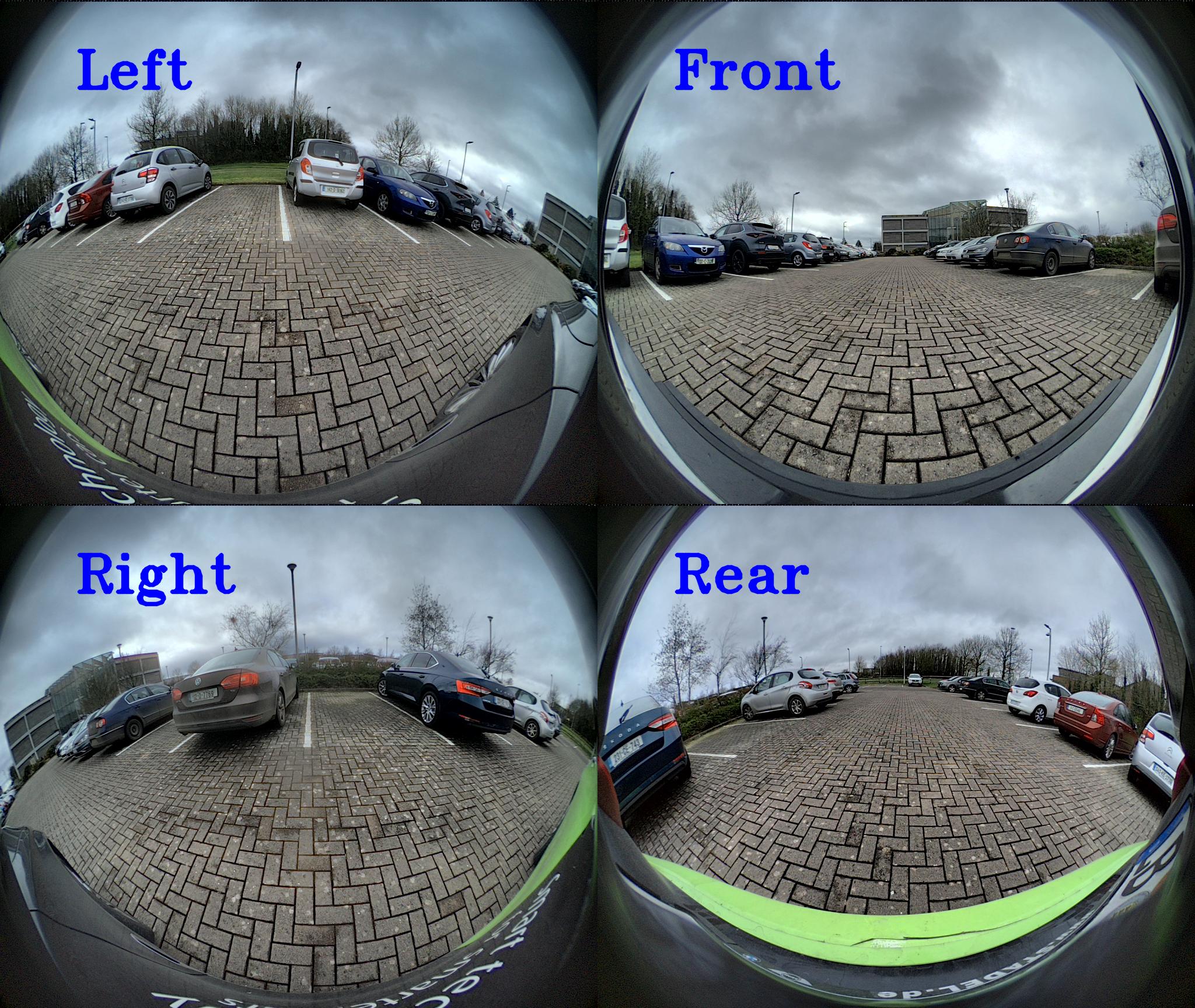}
        \includegraphics[scale=0.037]{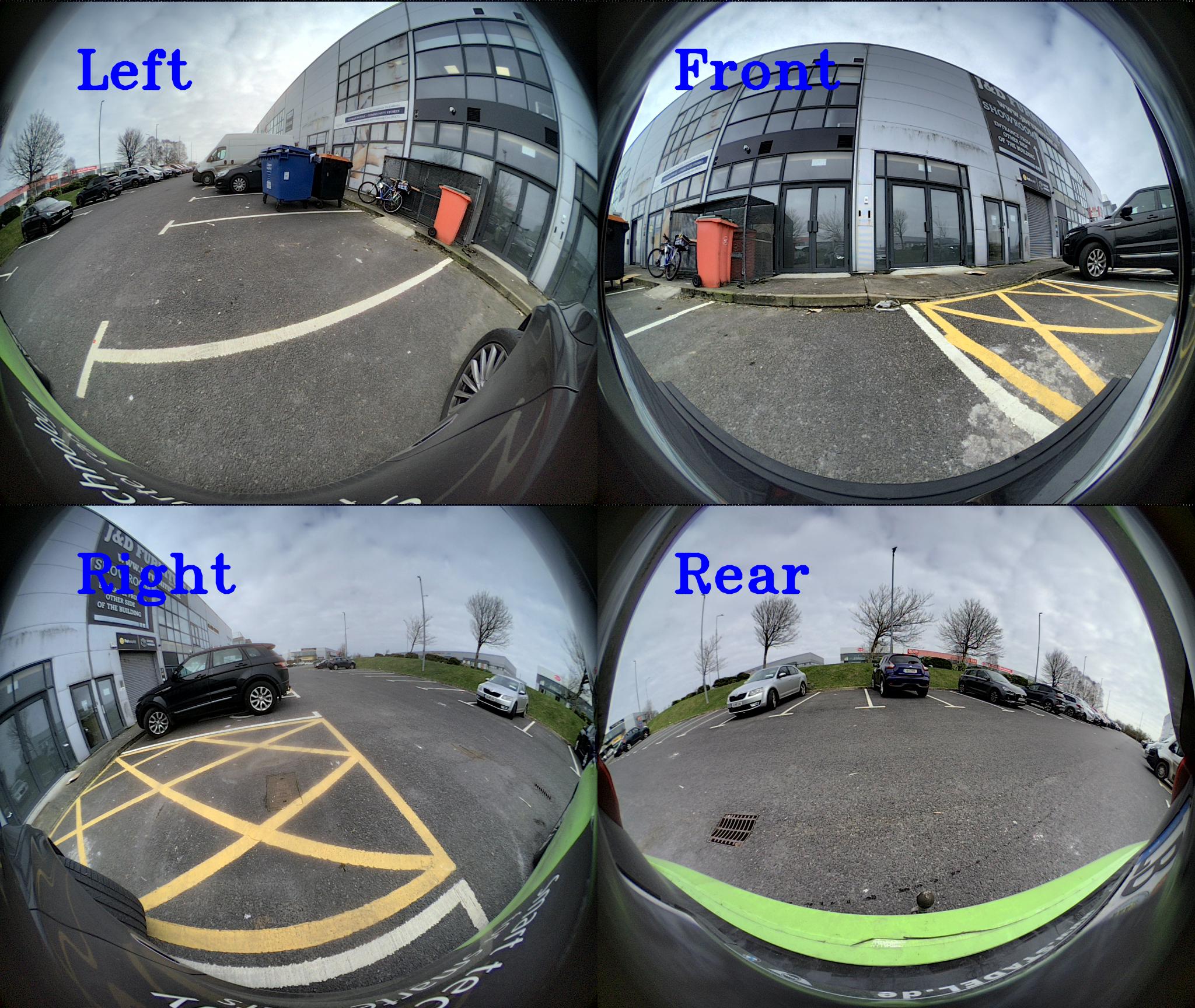}
    \caption{Fisheye images.}
\end{subfigure}
\begin{subfigure}{0.3\columnwidth}
    \includegraphics[scale=0.32]{images/results/reuse0004_7S-LBVS730.YUV.DAT.20230221.120033_BEV_61.jpg}
    \includegraphics[scale=0.32]{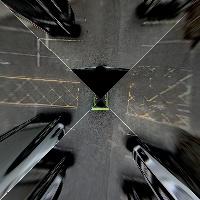}
    \includegraphics[scale=0.32]{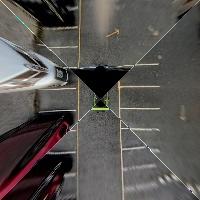}
     \includegraphics[scale=0.32]{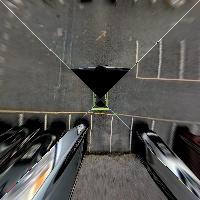}
        \includegraphics[scale=0.32]{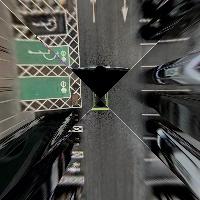}
        \includegraphics[scale=0.32]{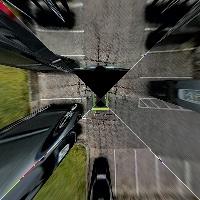}
        \includegraphics[scale=0.32]{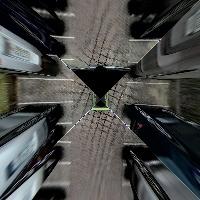}
         \includegraphics[scale=0.32]{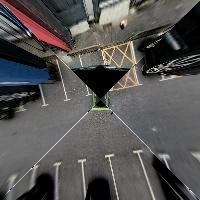}
        
    \caption{IPM.}
\end{subfigure}
\begin{subfigure}{0.3\columnwidth}
    \includegraphics[scale=0.32]{images/results/7S-LBVS730.YUV.DAT.20230221.120033_generated_61.jpg}
    \includegraphics[scale=0.32]{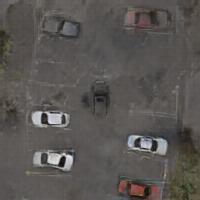}
    \includegraphics[scale=0.32]{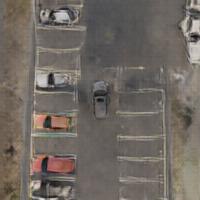}
     \includegraphics[scale=0.32]{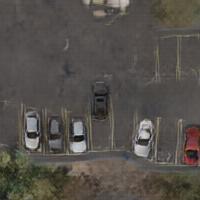}
        \includegraphics[scale=0.32]{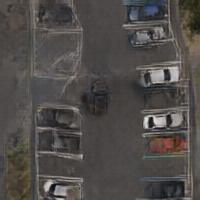}
          \includegraphics[scale=0.32]{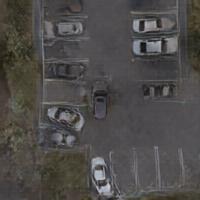}
        \includegraphics[scale=0.32]{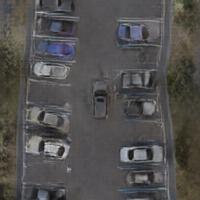}
        \includegraphics[scale=0.32]{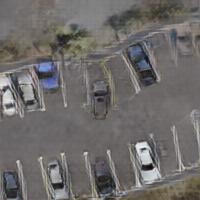}
    \caption{\textbf{\textit{$BevGAN^\dagger$}}.}
\end{subfigure}
\caption{Qualitative comparison between IPM and augmented BevGAN on real-world fisheye images. }
\label{fig:generalization}
\end{figure}

Table \ref{tab:kpi_gen_pdd} provides a comparative evaluation between BevGAN and \textbf{\textit{$BevGAN^\dagger$}}, the variant trained using previously cited augmentations. Despite that BevGAN outperforms \textbf{\textit{$BevGAN^\dagger$}} showing a difference of $0.64db$ in PSNR and $20\%$ in MS-SSIM, \textbf{\textit{$BevGAN^\dagger$}} demonstrates superior generalization capabilities, as highlighted in Figure \ref{fig:zero_shot}. Additional zero-shot inferences of IPM and \textbf{\textit{$BevGAN^\dagger$}} on our internal real dataset are illustrated in Figure \ref{fig:generalization}. The generated images demonstrate that \textbf{\textit{$BevGAN^\dagger$}} accurately locates vehicles and parking slots in the scene. Nevertheless, we report some distortions and a drop in textural quality as the captured distributions depend on the synthetic dataset on which the model was originally trained. That being said, \textbf{\textit{$BevGAN^\dagger$}} struggles to reproduce objects not encountered during the training phase, such as buildings and road markings, which are absent from Parallel Domain Dataset.

\begin{table}[tb]
\small
  \caption{Quantitative evaluation of BevGAN against \textbf{\textit{$BevGAN^\dagger$}} on Parallel Domain Dataset. }
  \label{tab:kpi_gen_pdd}
  \centering
  \setlength\tabcolsep{0.1pt}
  \begin{tabular}{@{}cccccc@{}}
    \toprule
    Method & PSNR $(\uparrow)$ & MS-SSIM $(\uparrow)$ & LPIPS $(\downarrow)$ & SD $(\downarrow)$& FID $(\downarrow)$\\
    \midrule     
    BevGAN & 23.34 & 0.81 & 0.17 & 0.18 & 52.7 \\
    \textbf{\textit{$BevGAN^\dagger$}} & 22.7 & 0.76 & 0.23 & 0.2 & 70\\
  \bottomrule
  \end{tabular}
\end{table}


%% file: paper_sections/conclusion.tex
\section{\uppercase{Conclusion}}

In this work, we introduce BevGAN : a novel geometry-guided \gls{cgan} model designed to generate a \acrshort{bev} image from a set of four surround-view fisheye images. BevGAN integrates two key elements~: a cross-view transformer-based generator and multi-scale discriminators. The generator operates across multiple scales and leverages fisheye-camera-aware positional embeddings to generate high-quality \acrshort{bev} images that faithfully represent the scene.

Experiments conducted on a synthetic dataset demonstrate that the proposed BevGAN outperforms leading methods used in parking assistance and vision monitoring systems, as well as state-of-the-art \gls{gan} approaches for cross-view generation. Moreover, experiments show that with just a few added augmentation strategies, BevGAN can effectively generalize to images acquired from real cameras.

BevGAN introduces promising performances for practical integration into advanced around-view systems for real-world vehicles. Notably, our method expands the covered area around the ego-vehicle to a range of $\pm12 m$, which is a significant improvement compared to the $\pm5 m$ coverage range offered by current systems.

Future works will focus on exploring novel view representations like Tri-Perspective View (TPV) representation \cite{tpv} \cite{6imgto3d} for a robust description of the 3D scene. Additionally, steps will be taken to collect a more diverse dataset encompassing a larger range of driving and parking scenarios.